%% file: main.tex
\PassOptionsToPackage{table}{xcolor}
\documentclass{article}

\usepackage{microtype}
\usepackage{graphicx}
\usepackage{subcaption}
\usepackage{booktabs}
\usepackage{hyperref}

\usepackage[preprint]{icml2027}

\usepackage[T1]{fontenc}
\input{math_commands.tex}

\usepackage{xurl}
\usepackage{amsmath}
\usepackage{array}
\usepackage{capt-of}
\usepackage[capitalise,nameinlink]{cleveref}  %

\renewcommand{\algorithmiccomment}[1]{\hfill$\triangleright$~#1}
\definecolor{tnavy}{HTML}{14477F}   %
\definecolor{thead}{HTML}{EAF2FA}   %
\definecolor{trule}{HTML}{B9C7D6}   %
\definecolor{tzebra}{HTML}{F5F8FB}  %
\definecolor{tours}{HTML}{FDF1E4}   %
\definecolor{toursd}{HTML}{C9741C}
\definecolor{toursh}{HTML}{F8E0C4}  %
\definecolor{tmuted}{HTML}{6B7280}  %
\definecolor{tgreen}{HTML}{1F5E24}  %
\definecolor{tgreenpale}{HTML}{EAF5EB}
\definecolor{tgreenzebra}{HTML}{F6FAF6}
\definecolor{tgreenrule}{HTML}{B7D3B9}
\definecolor{terr}{HTML}{A93226}    %
\newcommand{\tabsetup}{\setlength{\aboverulesep}{0pt}\setlength{\belowrulesep}{0pt}\renewcommand{\arraystretch}{1.22}}
\newcommand{\ttop}{\arrayrulecolor{tnavy}\specialrule{0.9pt}{0pt}{0pt}\arrayrulecolor{trule}}
\newcommand{\tbottom}{\arrayrulecolor{tnavy}\specialrule{0.9pt}{0pt}{0pt}\arrayrulecolor{trule}}
\newcommand{\tmid}{\arrayrulecolor{trule}\specialrule{0.4pt}{0pt}{0pt}}

\newcommand{\theadrow}{\rowcolor{thead}}

\newcommand{\hd}[1]{\leavevmode{\color{tnavy}#1}}
\newcommand{\oursrow}{\rowcolor{tours}}
\newcommand{\ours}{{\color{toursd}\textbf{\artisan{}}}}

\newcommand{\oh}[1]{\leavevmode{\color{toursd}#1}}
\newcommand{\panel}[2]{{\color{tnavy}\textbf{#1~#2}}}
\newcolumntype{O}{>{\columncolor{tours}}c}

\newcommand{\artisan}{\textsc{Artisan}}
\newcommand{\nkipy}{NKIPy}

\icmltitlerunning{\artisan{}: Unlocking LLM Kernel Optimization on Hardware Agents Have Yet to Master}

\begin{document}

\twocolumn[
  \icmltitle{\artisan{}: Unlocking LLM Kernel Optimization\\on Hardware Agents Have Yet to Master}

  \icmlsetsymbol{equal}{*}

  \begin{icmlauthorlist}
    \icmlauthor{Yufan Du}{ucla}
    \icmlauthor{Xuanfei Ren}{uw}
    \icmlauthor{Shaojie Xiang}{amazon}
    \icmlauthor{Jason Cong}{ucla}
  \end{icmlauthorlist}

  \icmlaffiliation{ucla}{University of California, Los Angeles, CA, USA}
  \icmlaffiliation{uw}{University of Wisconsin--Madison, Madison, WI, USA}
  \icmlaffiliation{amazon}{Amazon}

  \icmlcorrespondingauthor{Jason Cong}{cong@cs.ucla.edu}

  \icmlkeywords{LLM agents, kernel optimization, AI accelerators}

  \vskip 0.3in
]

\printAffiliationsAndNotice{}
\hypersetup{pdftitle={ARTISAN: Unlocking LLM Kernel Optimization on Hardware Agents Have Yet to Master},pdfauthor={Yufan Du, Xuanfei Ren, Shaojie Xiang, Jason Cong},pdfsubject={},pdfkeywords={}}
\begin{abstract}
As AI accelerators evolve, so must the software that realizes their
performance. LLM agents can automate kernel optimization, yet their
effectiveness on a particular accelerator depends on hardware-specific
knowledge of what to optimize and how to realize it.
We introduce \artisan{}, which acquires this knowledge through practice
on a few expert kernels without updating model weights.
Rather than imitating experts, \artisan{} uses expert--agent discrepancies
to discover missed optimization decisions, measures their effects on
hardware, and validates the resulting diagnostic tools and optimization
guides through independent writer attempts.
On 40 unseen Trainium~2 kernels, \artisan{} achieves
$1.16$--$3.43\times$ speedups over academic baselines with all kernels
verified; it also adapts to Trainium~3 and Tenstorrent Wormhole and Blackhole.
It achieves $1.58\times$ and $1.71\times$ speedups over the Trainium~2 and
Trainium~3 vendor compilers, respectively, and improves four existing
agentic optimization frameworks by $1.39$--$3.41\times$.
\end{abstract}
\section{Introduction}
\label{sec:intro}

\begin{figure}[t]
\centering
\begin{subfigure}[t]{0.49\linewidth}
    \centering
    \includegraphics[width=\linewidth]{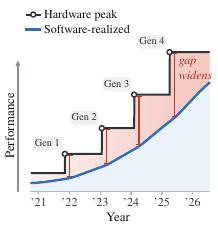}
    \caption{Hardware--software gap}
    \label{fig:intro-hw}
\end{subfigure}\hfill
\begin{subfigure}[t]{0.49\linewidth}
    \centering
    \includegraphics[width=\linewidth]{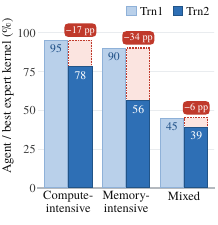}
    \caption{Agent--expert gap}
    \label{fig:intro-agent}
\end{subfigure}
\captionsetup{justification=raggedright}
\caption{\textbf{Hardware evolution creates recurring adaptation
needs.}
(a)~New accelerator generations introduce performance opportunities
that software takes time to realize (schematic).
(b)~On matched kernel tasks, agents attain a smaller fraction of
expert performance on Trainium~2 than on Trainium~1.}
\label{fig:intro-overview}
\end{figure}

\begin{figure*}[!t]
\centering
\includegraphics[width=\textwidth]{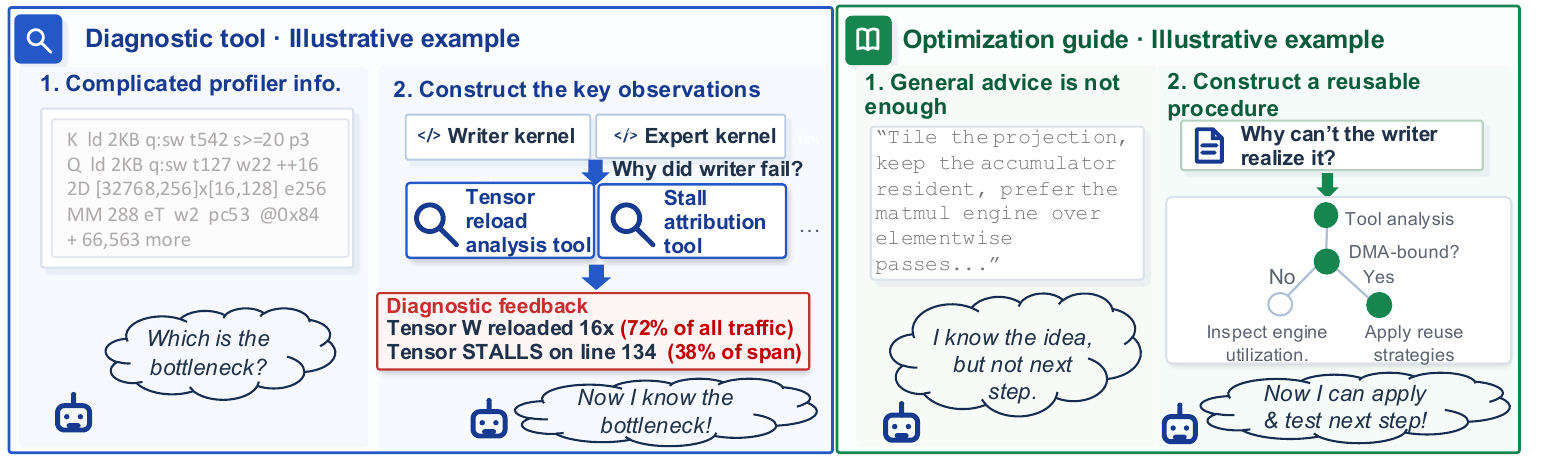}
\caption{\textbf{Two complementary gaps in hardware-specific
optimization knowledge.}
Left: execution feedback exposes performance signals, while
diagnostic knowledge connects them to optimization decisions.
Right: general optimization strategies specify what to achieve,
while implementation knowledge determines how to achieve it
effectively on the target hardware.}
\label{fig:motivation}
\vspace{-6pt}
\end{figure*}

AI accelerators are evolving rapidly, with major vendors moving
toward annual release cycles
\citep{caulfield2024oneyear,amd2024annual,vahdat2024trillium,barr2024trainium2}.
Realizing each generation's performance requires software to exploit
new architectural features, yet developing an efficient kernel can
take days or weeks \citep{cheng2026kernelagent,li2022platformaware}
(\Cref{fig:intro-hw}). The challenge is not only to automate kernel
optimization, but to make this automation keep pace with hardware
evolution.

LLM agents can approach expert-level kernel performance on mature GPU
platforms \citep{ouyang2025kernelbench,autocomp2025,cheng2026kernelagent}.
Yet general optimization ability does not guarantee mastery of a
particular accelerator: on matched tasks, agents attain a smaller
fraction of expert performance on Trainium~2 than on Trainium~1
(\Cref{fig:intro-agent}). This motivates a question complementary to
improving the underlying models: \textbf{how can we equip existing agents
with the knowledge needed to optimize kernels on hardware they have yet
to master?}

Modern LLMs already command general strategies such as tiling, reuse,
fusion, and overlap \citep{ouyang2025kernelbench,cheng2026kernelagent},
which remain relevant across architectures \citep{autocomp2025}.
What changes is how to recognize when a strategy will help and how
to exploit the architectural resources to realize it.
For example, knowing that reuse reduces memory traffic does not
tell an agent whether an operand is being repeatedly fetched in
its current implementation, nor how to retain it on chip without
introducing new overheads. We identify
two complementary gaps in hardware-specific knowledge
(\Cref{fig:motivation}).

\textbf{Diagnosing what to optimize.}
Profiler signals reveal execution behavior, but identifying an actionable
bottleneck requires interpreting them in the context of the hardware.
To isolate diagnosis from implementation, we give agents the same
repair rule and execution feedback for two Trainium~2 kernels.
Adding a diagnostic report that localizes the region requiring the
repair increases the number of candidates verified on both target and
held-out shapes from 6/120 to 119/120.

\textbf{Realizing how to optimize.}
Even a correct optimization direction leaves coupled hardware-specific
decisions open: data reuse, for example, depends on memory placement,
layout, and computation scheduling.
Given the same target design, agents realize it in only 11/480
candidates across two kernels using their own written lessons, versus
480/480 with a worked guide that explains the hardware-specific
implementation (\Cref{app:gap-controls}).
Thus, access to information about the hardware is not equivalent to
the ability to act on it: agents need knowledge that connects
observed execution to the appropriate implementation decisions.

\begin{figure*}[!t]
\centering
\begin{subfigure}[b]{0.42\linewidth}
    \centering
    \includegraphics[width=\linewidth]{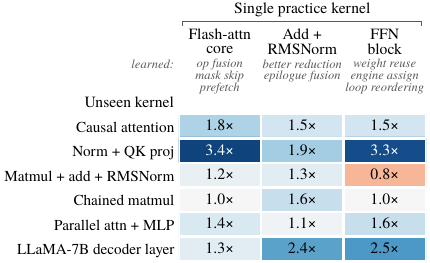}
    \caption{Cross-kernel knowledge transfer}
    \label{fig:transfer-matrix}
\end{subfigure}\hfill
\begin{subfigure}[b]{0.56\linewidth}
    \centering
    \includegraphics[width=\linewidth]{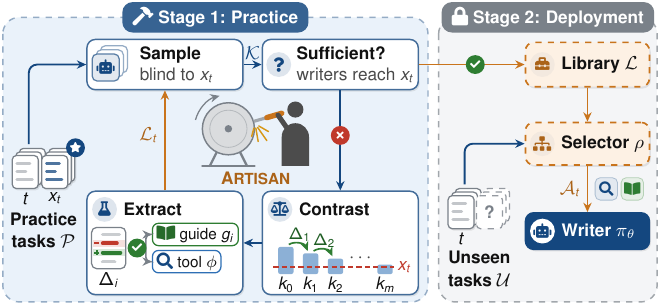}
    \caption{\artisan{}: practice and deployment}
    \label{fig:overview-flow}
\end{subfigure}
\caption{\textbf{Learning reusable optimization knowledge through
practice.}
(a)~Artifacts learned from individual practice kernels (columns)
improve structurally different unseen kernels (rows).
Each cell reports the speedup over the writer without artifacts.
(b)~During practice, \artisan{} identifies and evaluates
optimization differences between agent-generated and expert
kernels, extracting diagnostic tools and optimization guides
that are validated through independent optimization attempts.
During deployment, a learned selector $\rho$ retrieves relevant
artifacts from the frozen library for each unseen task, without
modifying the writer.}
\label{fig:overview}
\vspace{-5pt}
\end{figure*}

Where can agents acquire this knowledge?
Documentation describes hardware features and interfaces, while
learning from one's own execution is limited by the opportunities one
discovers (\Cref{app:motiv}). Expert kernels complement both sources: they demonstrate effective
decisions beyond those that agents have discovered; many of these
decisions recur across structurally different kernels
(\Cref{fig:transfer-matrix}). The challenge is to extract the knowledge
behind the expert solution rather than reproduce its code.

An expert demonstrates what is achievable, but not necessarily what
an agent needs to learn. Our key insight is to use the
\emph{discrepancy between an agent's own solutions and expert
implementations} as a learning signal. The discrepancy exposes
candidate optimization decisions that the agent has yet to exploit,
and device measurements distinguish beneficial changes from
incidental implementation differences. In contrast to learning from
successful examples alone, this makes knowledge acquisition responsive
to the agent's demonstrated limitations.

We introduce \artisan{} (\Cref{fig:overview}), which adapts existing
agents through \emph{practice} on a few expert kernels.
Starting from what writers achieve independently, it decomposes the
gap to an expert into measured optimization decisions and learns
\emph{diagnostic tools} to identify opportunities and
\emph{optimization guides} to realize them.
The resulting support is tested by fresh writers that never see the
expert: only independently successful task libraries are retained.
At deployment, a learned selector retrieves relevant artifacts from
the frozen library without modifying the writer.
Acquisition is thus separated from use, allowing knowledge to benefit
new tasks and writers. Our contributions are:

\begin{itemize}
    \item \textbf{Understanding hardware-specific knowledge gaps.}
    Controlled studies distinguish diagnosing what to optimize from
    realizing the optimization in code.
    \item \textbf{Learning through practice.}
    We turn measured expert--agent discrepancies into reusable tools
    and guides, validated through independent use.
    \item \textbf{Effective and transferable adaptation.}
    Across four accelerators, \artisan{} improves optimization on
    unseen tasks; on Trainium~2 it outperforms academic baselines by
    $1.16$--$3.43\times$ and improves four existing frameworks by
    $1.39$--$3.41\times$.
\end{itemize}

\section{Problem setup}
\label{sec:formulation}

We study hardware adaptation through the knowledge available to an
existing kernel optimization agent.

\textbf{Problem formulation.}
A task $t\sim\mathcal{D}_H$ on platform $H$ consists of a kernel
specification (semantics, shapes, and dtypes) and reference $r_t$.
The available knowledge is
$\mathcal{S}_H=(D,E,\{(t,x_t):t\in\mathcal{P}\})$:
documentation $D$; a harness $E=(M,C,T,P)$ for compilation
$M(k)$ (with diagnostics on failure), numerical verification
$C_t(k)\in\{0,1\}$, latency measurement $T(k)$, and profiling
$P(k)$; and a small practice set $\mathcal{P}$ with expert kernels
$x_t$. The unseen set $\mathcal{U}$ is sampled from $\mathcal{D}_H$,
disjoint from $\mathcal{P}$, and revealed only after learning is
complete. Expert implementations are available only for practice
tasks. The goal is a verified,
low-latency kernel for each unseen specification.

\textbf{The writer.}
We call an agent optimizing through the harness a \emph{writer},
whether a single model or a multi-role search pipeline.
We abstract it as a policy $\pi_\theta$ with fixed model weights,
prompts, and control flow. Given $t$ and optional artifacts
$\mathcal{A}$, the writer proposes candidates, observes execution
feedback, and revises under budget $B$:
$\mathcal{K}=\mathrm{Loop}_B(\pi_\theta;t,\mathcal{A})$ denotes
the resulting candidates and their feedback.
The writer always receives documentation and task instructions;
$\mathcal{A}=\emptyset$ denotes the original writer.
Our main experiments use a minimal writer without specialized
workflows or cross-task memory to isolate the effect of the artifacts;
we also augment four existing pipelines (\Cref{sec:transfer}).

\textbf{Objective.}
With $\theta$ fixed, we improve the writer through the artifacts.
Let $k^\star_t(\mathcal{A})=\operatorname{arg\,min}_{k\in\mathcal{K},\,C_t(k)=1}T(k)$
be its fastest verified candidate. If none verifies, we set
$k^\star_t(\mathcal{A})=r_t$ for scoring only (the reference is
not in $\mathcal{K}$), assigning $1\times$ speedup.
We seek a library $\mathcal{A}$ constructed solely from
$\mathcal{S}_H$, frozen before observing $\mathcal{U}$:
\begin{equation}
\max_{\mathcal{A}}\;\;
\mathbb{E}_{t\sim\mathcal{D}_H}\!\left[
\log\frac{T(r_t)}{T\big(k^\star_t(\mathcal{A}_t)\big)}
\right],
\label{eq:objective}
\end{equation}
where $\mathcal{A}_t\subseteq\mathcal{A}$ is the support selected
for $t$ and the expectation also covers writer sampling.
This objective maximizes geometric-mean speedup.

\section{The \artisan{} algorithm}
\label{sec:algorithm}

\begin{figure*}[!t]
\centering
\begin{minipage}[b]{0.68\textwidth}
\begin{algorithm}[H]
\caption{\artisan{} practice}
\label{alg:practice}
\footnotesize
\begin{algorithmic}[1]
\REQUIRE practice tasks $\mathcal{P}$ with experts;
writer $\pi_\theta$; harness $E$
\ENSURE library $\mathcal{L}$ and selector $\rho$
\STATE $\mathcal{L}\gets\emptyset$;\ \
$\rho\gets\rho_0$;\ \
$\mathcal{P}_{\rm seen}\gets\emptyset$
\FOR{each practice task $t$ with expert $x_t$}
  \STATE $\mathcal{L}_t\gets\emptyset$;\ \
  $\mathcal{A}_t\gets\rho(t;\mathcal{L}_t)$;\ \
  $\mathcal{K}\gets\textsc{Sample}(t,\mathcal{A}_t)$
  \WHILE{$\mathcal{K}$ fails the independent-use
  test~\labelcref{eq:sufficient} and budget remains}
    \STATE $(k_0,\dots,k_m)\gets
    \textsc{Contrast}(\mathcal{K},x_t)$
    \COMMENT{invoke contrast agent}
    \STATE $\mathcal{L}_t\gets
    \textsc{Extract}(k_0,\dots,k_m;\mathcal{K},\mathcal{L}_t)$
    \COMMENT{invoke extraction agent}
    \STATE $\rho\gets
    \textsc{ReviseSelector}(\rho;t,\mathcal{K},\mathcal{L}_t)$;\ \
    $\mathcal{A}_t\gets\rho(t;\mathcal{L}_t)$
    \STATE $\mathcal{K}\gets\textsc{Sample}(t,\mathcal{A}_t)$
  \ENDWHILE
  \IF{$\mathcal{K}$ passes test~\labelcref{eq:sufficient}}
    \STATE $\mathcal{L}\gets\mathcal{L}\cup\mathcal{L}_t$;\ \
    $\mathcal{P}_{\rm seen}\gets\mathcal{P}_{\rm seen}\cup\{t\}$
    \STATE $\rho\gets
    \textsc{ReviseSelector}(\rho;\mathcal{P}_{\rm seen},\mathcal{L})$
  \ENDIF
\ENDFOR
\STATE \textbf{return} $(\mathcal{L},\rho)$
\end{algorithmic}
\end{algorithm}
\end{minipage}\hfill
\begin{minipage}[b]{0.3\textwidth}
\centering
\includegraphics[width=0.9\linewidth]{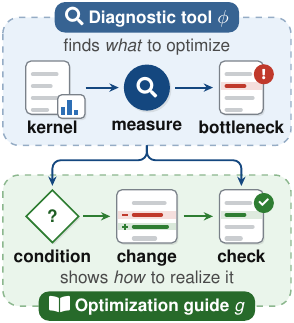}
\captionsetup{justification=raggedright}
\caption{Two complementary forms of learned knowledge:
a diagnostic tool $\phi$ and an optimization guide $g$.}
\label{fig:artifacts}
\end{minipage}
\end{figure*}

\textbf{Overview.}
To achieve objective~\labelcref{eq:objective}, \artisan{} learns a
library $\mathcal{L}$ and selector $\rho$, delivering
$\mathcal{A}_t=\rho(t;\mathcal{L})\subseteq\mathcal{L}$ to each task.
The library captures both what a writer needs to observe and what
it needs to know to turn that observation into an optimization.
Specifically, it contains two complementary forms of knowledge
(\Cref{fig:artifacts}): a \emph{diagnostic tool} $\phi$ analyzes a
candidate's code and profiler information to report hardware behavior
$\phi(k)$; an \emph{optimization guide} $g$ describes when a strategy
applies, how to implement it on $H$, and how to check its effect.
Both describe optimization at the level of hardware behavior rather
than task semantics, so that a writer can reuse a lesson on a kernel
unrelated to the one from which it was acquired.
The crucial distinction is that a tool computes a finding from a
candidate kernel, while a guide supplies a procedure conditioned on
such a finding.

\Cref{alg:practice} shows how practice learns both the knowledge and
its delivery. Each task starts with an empty library $\mathcal{L}_t$.
Three separately prompted roles attempt optimization
(\textsc{Sample}), investigate the gap to the expert
(\textsc{Contrast}), and turn measured differences into reusable
artifacts (\textsc{Extract}). Maintaining separate roles preserves
the writer's independence: the contrast and extraction agents have
access to expert-derived evidence, whereas the writer sees only the
selected support and its own task feedback. Subsequent independent
attempts test and refine the support. Accepted task libraries are pooled and the
selector is refined on prior practice tasks.

\textbf{Discovering optimization knowledge through contrast.}
Endpoint comparisons reveal a performance gap but not which of many
interacting implementation differences account for it.
\textsc{Contrast} decomposes this gap into a \emph{ladder} of
measured changes from the fastest verified writer kernel $k_0$
toward expert $x_t$. At each step, it compares code, per-tensor
traffic, engine utilization, and timelines, identifies a decision
$\Delta_i$ present in the expert but missing in $k_{i-1}$, and
constructs $k_i=k_{i-1}\oplus\Delta_i$.
A decision may combine coordinated transformations when their
benefits depend on one another. Each accepted transition must satisfy
\begin{equation}
C_t(k_i)=1
\qquad\text{and}\qquad
T(k_i)<T(k_{i-1}).
\label{eq:rung}
\end{equation}
The ladder stops at $T(k_m)\leq(1+\epsilon)T(x_t)$ or upon exhausting
the contrast budget. Each rung thus establishes the benefit of a specific decision in
the context of the current implementation. The intermediate states
also expose which behavior changes when that decision is realized.
They provide evidence for constructing both the diagnostic tool
and the guide, rather than asking an agent to infer from two
endpoints which structural differences are responsible for the gap.
The ladder also makes feedback useful for learning: when changing
the computation mapping reduces vector-engine work while preserving
tensor-engine work, the measurements help identify the source of the
benefit. This behavior, rather than an entire expert implementation,
is what the extraction agent must explain.

\textbf{Encoding reusable optimization knowledge.}
The usefulness of each transition beyond its original task depends
on whether its underlying decision can be expressed in terms of
observable behavior and applicability conditions.
\textsc{Extract} examines the change, its measured effect, and
preceding writer attempts to build a guide capturing what motivates
the optimization, how to realize it, and the expected effect.
When existing feedback does not adequately expose the behavior, it
also builds a diagnostic tool.
For example, in \Cref{fig:motivation}, the writer repeatedly reloads
an operand that the expert retains on chip. A per-tensor reload tool
makes the repeated fetching observable; a guide explains how to
reorganize computation around the resident operand. Because these
artifacts describe the observable behavior and implementation
decision rather than the original operation, the same support can
help a writer optimize a different computation with a similar
memory bottleneck.
The diagnosis must identify behavior present in $k_{i-1}$, absent in
the expert, and resolved in $k_i$. An audit checks that artifacts
omit task-specific operator names, fixed shape constants, and
expert-code fragments (\Cref{app:practice-validation,tab:diagnostic-tools}).

\textbf{Learning through independent use.}
A profitable change is worth learning, but only an independent
optimization attempt establishes whether the learned support helps a
writer realize it. \textsc{Sample} invokes three fresh writers with
a correct starting kernel, documentation, the harness, and
$\mathcal{A}_t=\rho(t;\mathcal{L}_t)$, without access to the expert
or practice-agent conversations. Each optimizes under budget $B$.
Let $k_j$ denote writer $j$'s fastest verified candidate.
The independent-use test requires at least two writers to approach
expert performance:
\begin{equation}
\big|\{\,j\in\{1,2,3\}:
T(k_j)\leq(1+\epsilon)T(x_t)\,\}\big|\geq 2.
\label{eq:sufficient}
\end{equation}
A writer without a verified candidate does not pass. Requiring
repeated success reduces dependence on a single favorable sample.
Unlike the ladder, which evaluates whether a change is profitable,
this test evaluates whether the writer can make the change itself
using the support. Unsuccessful trajectories reveal
whether a tool fails to expose an opportunity, a guide fails to teach
its realization, or relevant artifacts are misselected.
\textsc{Extract} and \textsc{ReviseSelector} refine the support
accordingly, and the contrast agent can start another ladder from
the improved writer kernel. A task library is accepted upon passing
the test and discarded if its practice budget expires first.

\textbf{Learning when to apply knowledge.}
An optimization's value depends on its applicability: retaining
operands on chip helps only if repeated transfers are costly and the
working set fits. The selector therefore uses structured task facts
(operation classes, shapes, and dtypes) rather than wording alone
\citep{autoguide2024} to determine artifact scopes, ranking, and
presentation. Candidate-specific conditions are checked during
optimization by the writer. Starting from applicability descriptions
($\rho_0$), \textsc{ReviseSelector} learns delivery rules from
independent-use trajectories. When a task library joins the pool,
the selector is regression-tested on prior accepted tasks using
the expanded library. If useful knowledge is missing, the selector
can broaden the conditions under which an artifact is delivered;
if unrelated support distracts the writer, it can refine scope or
ranking. Thus the selector is learned with the same feedback as the
artifacts rather than fixed independently of their contents
(\Cref{app:retrieval}).

At deployment, $\mathcal{L}$ and $\rho$ are frozen. The original
writer receives $\rho(t;\mathcal{L})$ and optimizes the unseen task
through its existing harness and budget. On another platform, the same
procedure can acquire a new library for its execution model.

\section{Experiments}
\label{sec:setup}

\subsection{Setup}

\textbf{Tasks.}
Our primary Trainium~2 benchmark contains 50 public kernels in the
AWS Neuron Kernel Interface (NKI) \citep{nki2025}, drawn from AWS
resources and Autocomp, AccelOpt, and NKI-Agent
\citep{nkilib2026,autocomp2025,accelopt2025,nkiagent2026}.
It spans operators, fused computations, model blocks, and shape
regimes. NKI's partition and free dimensions, multiple compute
engines, and explicit on-chip data movement make optimization
decisions sensitive to both the computation and its shape.
Ten kernels with strong experts cover recurring motifs in attention,
normalization and projection, feed-forward networks, reductions,
layout, and reuse; forty distinct kernels are held out.
The split tests whether knowledge of recurring optimization behavior
transfers across operator compositions and resource regimes
(\Cref{app:setup}).

\textbf{Practice.}
Experts are official AWS kernels or tutorials when available,
otherwise the fastest verified public implementations from prior NKI
systems. Each task starts with an empty library; the selector is
regression-tested as accepted libraries are pooled.
We set $\epsilon=0.03$ for the ladder and independent-use test, with
at most 24 revisions and 600 seconds per task.
Practice yields 51 diagnostic tools and 37 guides, covering computation
strategies (32\%), engine utilization (25\%), memory and data movement
(18\%), among other topics (\Cref{app:practice-validation,app:method,app:retrieval}).

\textbf{Evaluation protocol.}
In the primary Trainium~2 experiment, all methods generate kernels from specifications through
the same harness, using Opus~4.7 with six attempts, three turns,
and default reasoning settings. We select the fastest verified
generated kernel after serial remeasurement. Final verification
uses five full-shape inputs against an FP32 PyTorch reference.
The source of the latency reference \nkipy{} \citep{nkipy2026}
is hidden from writers, and the reference is excluded from candidate
selection.
We report verified coverage (the fraction of tasks with a verified
kernel) and geometric-mean speedup over the reference. We compare
across all forty tasks under objective~\labelcref{eq:objective}
(unverified tasks score $1\times$), as well as on each baseline's
verified set, which isolates speed from coverage. Each condition is repeated three times; we use the median
verified-set-speedup run for coverage, token use, and paired and
all-task scores. Paired bootstrap intervals resample kernels within
each common verified set (\Cref{app:metrics}). All forty final
\artisan{} kernels pass all five inputs (200/200 kernel--input checks).

\textbf{Comparisons.}
To distinguish the value of acquired knowledge from the effect of
online exploration, we compare against methods that learn reusable
support and methods that specialize in per-task search. Five
knowledge-acquisition baselines learn from the same experts and
freeze their support: prompt evolution (GEPA \citep{gepa2025}),
instruction and demonstration tuning (DSPy/MIPROv2
\citep{dspy2024,mipro2024}), experiential insights (ExpeL
\citep{expel2024}), reusable skills (Voyager \citep{voyager2023}),
and conditional guidelines (AutoGuide \citep{autoguide2024}).
Four online NKI pipelines use their own search procedures:
Autocomp \citep{autocomp2025}, AccelOpt \citep{accelopt2025},
NKI-Agent \citep{nkiagent2026}, and AlphaEvolve-style search
\citep{alphaevolve2025}; each is also tested with the same frozen
\artisan{} support. We additionally evaluate LATS \citep{lats2024}
and port the GPU workflows KernelAgent and Astra
\citep{cheng2026kernelagent,astra2025} (\Cref{app:setup,sec:related}).

\subsection{How effective is the learned knowledge on unseen kernels?}
\label{sec:transfer}

\textbf{Practice improves optimization on unseen kernels.}
With the same experts, \artisan{} produces kernels
$1.16$--$1.24\times$ faster than five knowledge-acquisition baselines;
at the same online budget, it outperforms four search pipelines by
$1.37$--$3.43\times$ (\Cref{tab:main}).
The gains also hold on common verified sets: every paired 95\%
bootstrap interval lies above $1$ (\Cref{app:metrics}).
Overall, \artisan{} reaches $1.58\times$ over \nkipy{} with 40/40
verified (three repetitions: $1.56$--$1.58\times$).

\begin{table}[t]
\centering
\caption{\textbf{Optimization performance on 40 unseen
Trainium~2 kernels.}
\emph{Faster by}: the speedup of \artisan{} over each method,
measured across all 40 tasks (Eq.~(\ref{eq:objective})) and
across the kernels verified by that method (common set).
\artisan{} verifies 40/40 kernels.
All methods use Opus~4.7 and the same six-attempt,
three-turn budget.}
\label{tab:main}
\label{tab:mechanism-baselines}
\small
\tabsetup
\renewcommand{\arraystretch}{1.08}
\setlength{\tabcolsep}{5pt}
\begin{tabular}{lccc}
\ttop
\theadrow & & \multicolumn{2}{c}{\hd{\artisan{} faster by}} \\
\theadrow \hd{Method} & \hd{Verified} &
\hd{All tasks} & \hd{Common set} \\
\tmid
\multicolumn{4}{l}{\panel{(a)}{Learning from the same practice experts}} \\
GEPA & 39/40 & $1.16\times$ & $1.13\times$ \\
DSPy/MIPROv2 & 39/40 & $1.18\times$ & $1.18\times$ \\
ExpeL & 39/40 & $1.21\times$ & $1.17\times$ \\
Voyager & 39/40 & $1.22\times$ & $1.21\times$ \\
AutoGuide & 39/40 & $1.24\times$ & $1.23\times$ \\
\tmid
\multicolumn{4}{l}{\panel{(b)}{Online search pipelines}} \\
AlphaEvolve-style & 24/40 & $1.37\times$ & $1.15\times$ \\
Autocomp & 38/40 & $1.60\times$ & $1.63\times$ \\
AccelOpt & 39/40 & $2.82\times$ & $2.89\times$ \\
NKI-Agent & 40/40 & $3.43\times$ & $3.43\times$ \\
\tbottom
\end{tabular}
\vspace{-4pt}
\end{table}

\begin{table}[t]
\centering
\caption{\textbf{Practice enables a different computation mapping.}
Device profile of a transpose-heavy kernel (engine activity can overlap).}
\label{tab:transpose-profile}
\small
\tabsetup
\setlength{\tabcolsep}{3pt}
\begin{tabular}{lrrrr}
\ttop
\theadrow \hd{Method} & \hd{Wall} & \hd{Tensor} & \hd{Vector} & \hd{Vector inst.} \\
\theadrow & \hd{(ms)} & \hd{(ms)} & \hd{(ms)} & \\
\tmid
AccelOpt & 33.3 & 3.4 & 31.2 & 142k \\
Autocomp & 32.2 & 4.2 & 30.1 & 151k \\
\oursrow \ours & 4.8 & 3.3 & 3.4 & 15k \\
\tbottom
\end{tabular}
\end{table}

\textbf{Practice changes what the writer explores.}
Can more search uncover the same opportunities? With 138--244 LLM
calls per kernel (six to ten times \artisan{}'s 24), Autocomp,
AccelOpt, and AlphaEvolve-style search reach $1.18$--$1.25\times$
over \nkipy{}, versus $1.58\times$ for \artisan{}
(\Cref{app:online-budgets}). \Cref{tab:transpose-profile} illustrates why: on a transpose-heavy
kernel, extended search retains a vector-heavy data-rearrangement
strategy, while \artisan{} issues roughly ten times fewer vector
instructions with similar tensor-engine work.
On Trainium~2, layout conversion can consume compute-engine time or
be combined with data movement \citep{trn2-dma-transpose}.
The learned support enables a different computation mapping, reducing
wall time from 32--33\,ms to 4.8\,ms.
LATS, KernelAgent, and Astra verify 32/40, 38/40, and 26/40 kernels,
respectively. A broader implementation audit identifies missed
opportunities for engine overlap, PSUM accumulation, partition-aware
layouts, and ISA-level fusion (\Cref{app:implementation-audit}).
Across the forty tasks, \artisan{} uses specialized instructions for
18 kernels, compared with seven for AccelOpt and none for the
unassisted writer. For instance, a native scan implements the recurrence
in a Mamba kernel, which runs $4.3\times$ faster than the median
verified implementation omitting this instruction; a cross-block
PSUM accumulation strategy yields $2.8\times$ on SDPA.
These examples connect the aggregate gains to the hardware-specific
optimizations the original writers rarely exploit; the audited
comparisons use verified alternatives that omit the indicated
technique, while the ladder itself measures individual changes.

\begin{table}[t]
\centering
\caption{\textbf{Knowledge transfer across optimization pipelines.}
All-task geometric-mean speedup over \nkipy{} and verified coverage,
before and after adding the same frozen \artisan{} support.}
\label{tab:pipeline-transfer}
\small
\tabsetup
\renewcommand{\arraystretch}{1.08}
\setlength{\tabcolsep}{3pt}
\begin{tabular}{lcccc}
\ttop
\theadrow & \multicolumn{2}{c}{\hd{Original}} & \multicolumn{2}{c}{\hd{With \artisan{}}} \\
\theadrow \hd{Pipeline} & \hd{Speedup} & \hd{Verified} & \hd{Speedup} & \hd{Verified} \\
\tmid
Autocomp & $0.99\times$ & 38/40 & $1.59\times$ & 40/40 \\
AccelOpt & $0.56\times$ & 39/40 & $1.55\times$ & 40/40 \\
NKI-Agent & $0.46\times$ & 40/40 & $1.57\times$ & 40/40 \\
AlphaEvolve-style & $1.15\times$ & 24/40 & $1.60\times$ & 40/40 \\
\tbottom
\end{tabular}
\end{table}

\textbf{Learned knowledge complements existing search pipelines.}
If practice learns knowledge independent of a particular search
procedure, the same artifacts should benefit different writers.
We therefore supply the original frozen library and selector to each
pipeline, preserving its own control flow and online budget.
As \Cref{tab:pipeline-transfer} shows, these paired variants improve
the pipelines' original scores by $1.39$--$3.41\times$ and all
achieve full verified coverage.
Despite different initial performance and search policies, including
AccelOpt's optimization memory, the four pipelines converge to a
similar performance range. For instance, AccelOpt accumulates optimization experience from its
own search, whereas \artisan{} introduces decisions discovered
through expert contrast and tested through independent use.
Practice thus complements the different workflows through a shared
knowledge interface rather than requiring a particular search procedure.

\subsection{What makes practice effective?}
\label{sec:ablations}
\label{sec:principles}

\Cref{tab:ablations} isolates the acquisition, representation, and
delivery of knowledge.

\textbf{Practice turns expert solutions into usable knowledge.}
Providing ten expert kernels and official optimization documentation
is $1.34\times$ slower than full \artisan{} (no artifacts:
$1.70\times$, only 22/40 verified).
Extracting guides directly from expert--writer differences leaves a
$1.21\times$ gap; the measured ladder reduces it to $1.11\times$;
independent-use testing closes the remaining gap.
The ladder identifies beneficial changes that are otherwise
entangled in an expert implementation; independent use then
tests whether the acquired lessons are sufficiently concrete for
the writer to act on. These stages also change behavior: reuse of transposed weights,
present in the same experts throughout, appears in 3\% of generated
kernels after direct extraction, 11\% after the ladder, and 30\%
after full practice. Measuring a change establishes its benefit;
testing independent use makes it actionable.
On the ten practice kernels, fresh writers with learned support match
or improve every expert ($1.15\times$ geometric mean, up to
$1.36\times$; \Cref{tab:practice-expert}).

\begin{table}[t]
\centering
\caption{\textbf{The acquisition, representation, and delivery
of knowledge contribute to effective practice.}
Speedup of full \artisan{} over each variant on the 40 unseen
Trainium~2 kernels (all tasks, Eq.~(\ref{eq:objective})).}
\label{tab:ablations}
\label{tab:practice-loop}
\small
\tabsetup
\renewcommand{\arraystretch}{1.06}
\setlength{\tabcolsep}{5pt}
\resizebox{\columnwidth}{!}{%
\begin{tabular}{lc}
\ttop
\theadrow \hd{Variant} & \hd{Full \artisan{} faster by} \\
\tmid
\multicolumn{2}{l}{\panel{(a)}{How knowledge is acquired}} \\
No artifacts & $1.70\times$ \\
Expert kernels + official documentation & $1.34\times$ \\
Guides from a direct expert--writer diff & $1.21\times$ \\
Measured ladder, no independent-use test & $1.11\times$ \\
\tmid
\multicolumn{2}{l}{\panel{(b)}{How knowledge is represented and delivered}} \\
Random guides, no selector & $1.22\times$ \\
Whole library, no selector & $1.19\times$ \\
Tools only & $1.09\times$ \\
Guides only & $1.05\times$ \\
\tmid
\multicolumn{2}{l}{\panel{(c)}{Online exploration budget}} \\
One attempt instead of six & $1.36\times$ \\
Three attempts instead of six & $1.27\times$ \\
\tbottom
\end{tabular}}
\vspace{-4pt}
\end{table}

\textbf{Tools and guides are complementary.}
\label{sec:mechanism-comparison}
The matched controls in \Cref{sec:intro,app:gap-controls} isolate
diagnosing where to repair and realizing a fixed design.
For diagnosis, the added report identifies the affected region without
changing the repair rule; verification on held-out shapes checks
whether the resulting repair generalizes.
For realization, the guide teaches implementation of the same design
rather than proposing an alternative optimization; on the two
kernels it reduces latency from 2,112 to 1,390\,$\mu$s and from
223 to 148\,$\mu$s, respectively.
The distinct effects explain why the artifacts serve complementary
roles in the writer's optimization loop. These
capabilities also complement each other in end-to-end optimization:
tools alone or guides alone are $1.09\times$ and $1.05\times$
slower than both, respectively.

\textbf{Effective knowledge depends on its delivery.}
Providing all 88 artifacts rather than selecting relevant ones is
$1.19\times$ slower (36/40 verified); randomly selected guides are
$1.22\times$ slower (37/40). The library contains optimizations that are effective under different
resource constraints; delivery must therefore reflect the current
task's properties rather than merely the amount of knowledge
available. Learning applicability alongside the knowledge itself
helps writers focus on relevant decisions.

\textbf{Practice complements exploration.}
With learned support fixed, six attempts outperform one or three by
$1.36\times$ and $1.27\times$. Together with the extended-search
results, this establishes complementary gains: practice expands
the optimization opportunities available to the writer, while
search explores their realization.

\subsection{How does learned knowledge generalize?}
\label{sec:practice-size}

\begin{figure}[t]

\centering
\captionsetup[subfigure]{skip=2pt}
\begin{subfigure}[b]{0.43\linewidth}
    \centering
    \includegraphics[width=\linewidth]{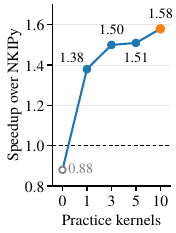}
    \caption{Practice-set size}
    \label{fig:practice-count}
\end{subfigure}\hspace{0.03\linewidth}
\begin{subfigure}[b]{0.52\linewidth}
    \centering
    \includegraphics[width=\linewidth]{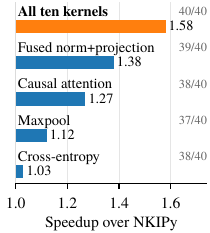}
    \caption{Practice on one kernel}
    \label{fig:practice-single}
\end{subfigure}
\captionsetup{justification=centering,skip=4pt}
\caption{\textbf{Knowledge reuse from a small practice set.}
Verified-set geometric-mean speedup over \nkipy{} on forty unseen kernels versus (a)~practice-set size and (b)~the single kernel practiced (top: all ten).}
\label{fig:practice-size}

\end{figure}

\textbf{A small practice set enables broad reuse.}
Varying the practice set among one, three, five, and ten kernels
reveals how knowledge scales across the same 40 held-out tasks
(\Cref{fig:practice-count}).
Without artifacts, the writer achieves $0.88\times$ over \nkipy{}
on verified kernels and only 22/40 coverage.
A single fused normalization--projection kernel already yields
$1.38\times$ over \nkipy{} (39/40 verified), versus $1.58\times$
with all ten (40/40). Although kernel semantics differ, decisions about memory residency,
layout, and engine assignment recur. For example, attention practice
uses 2,048-token sequences, whereas the held-out tasks include a
16,384-token online-attention update and grouped-query attention.
These regimes call for distinct tiles and memory working sets;
support that describes when a decision is effective can be reused
without duplicating the original solution.

\textbf{Practice tasks differ in the knowledge they reveal.}
Across four representative single-kernel practices, speedups range
from $1.03\times$ to $1.38\times$ (\Cref{fig:practice-single}).
For fused normalization--projection, validated code examples yield
$1.40\times$ versus $1.27\times$ for prose alone.
In \Cref{fig:transfer-matrix}, weight reuse and engine assignment
learned from an FFN kernel more than double the performance of a
LLaMA-7B decoder layer. Practice tasks can therefore be valuable
for the transferable decisions they expose.

\textbf{Learning cost is amortized through reuse.}
\label{sec:token-cost}
Practice consumes 1.32M input and 0.25M output tokens (\$14) for ten
kernels, versus GEPA's 0.89M and 0.75M (\$22).
Deployment uses 320k input and 52k output tokens per task (practice
baselines: 174k--324k input).
To compare the cost of learning with spending that budget on per-task
optimization, we amortize the cost of practice over 40 tasks and
grant the baselines the corresponding additional online budget. Even
with this additional budget, the strongest reaches $1.38\times$
versus \artisan{}'s $1.58\times$ over \nkipy{}
(\Cref{app:amortized-budget}). Practice pays for knowledge once,
then reuses it across tasks.

\begin{table*}[!t]
\centering
\caption{\textbf{Practice across writer models and accelerator architectures.}
Relative speedup of \artisan{} over each baseline: ratios of
geometric-mean speedups over the vendor reference on Trainium, and
common-verified-kernel speedups averaged over four run pairings on
Tenstorrent. The two generations within each hardware family use the
same held-out workload benchmark.}
\label{tab:newer-platform}
\small
\tabsetup
\setlength{\tabcolsep}{8pt}
\begin{tabular}{lcccc}
\ttop
\theadrow \hd{Hardware, writer} & \hd{GEPA} & \hd{DSPy/MIPROv2} & \hd{ExpeL} & \hd{Voyager} \\
\tmid
Trainium~2, Opus~4.7 & $1.16\times$ & $1.18\times$ & $1.21\times$ & $1.22\times$ \\
Trainium~2, Opus~5.5 & $1.17\times$ & $1.14\times$ & $1.16\times$ & $1.19\times$ \\
Trainium~3, Opus~5.5 & $1.20\times$ & $1.19\times$ & $1.28\times$ & $1.25\times$ \\
Wormhole n150, Opus~4.7 & $1.50\times$ & $1.43\times$ & $1.35\times$ & $1.42\times$ \\
Blackhole p150, Opus~4.7 & $1.48\times$ & $1.51\times$ & $1.50\times$ & $1.47\times$ \\
\tbottom
\end{tabular}
\end{table*}

\subsection{How does practice extend across models and hardware?}
\label{sec:newer-platform}

As models and accelerators evolve, adaptation should both benefit from
stronger writers and acquire knowledge for new hardware capabilities.
We examine these dimensions in \Cref{tab:newer-platform}.

\textbf{Knowledge transfers across models.}
With the same frozen Opus~4.7 artifacts, Sonnet~4.6 reaches
$1.29\times$ over \nkipy{} (39/40 verified) and Fable~5.1 reaches
$1.70\times$ (40/40). Practice thus supports different writer
models as well as different workflows.

\textbf{Practice complements stronger models.}
Rerunning both practice and evaluation with Opus~5.5 on Trainium~2
improves \artisan{} and the baselines. \artisan{} reaches
$1.65\times$ over \nkipy{}, versus $1.45\times$ for the strongest
baseline (14\% improvement). Improving model capability and acquiring
hardware-specific knowledge are complementary.

\textbf{Practice adapts across hardware generations.}
Trainium~3 adds packed MX operands, quantized layouts, and background
transpose operations that introduce new layout, instruction-selection,
and scheduling decisions \citep{aws2025trainium3}.
We use the same held-out workload benchmark as on Trainium~2,
allowing us to examine adaptation across hardware generations on
matched tasks. Independently practicing with Opus~5.5 and six
shared AWS expert kernels yields
$1.71\times$ over \nkipy{}, versus $1.44\times$ for the strongest
baseline (19\% improvement). Practice continues to acquire knowledge
as the architecture changes.

\textbf{Practice extends across accelerator architectures.}
Tenstorrent Wormhole n150 and Blackhole p150 expose grids of 64
and 110 RISC-V-based nodes, each executing cooperating read, compute,
and write programs in TT-Lang. Optimization requires coordinating
distributed computation and inter-node data movement.
We evaluate Wormhole and Blackhole on the same thirteen held-out
workloads (with shapes scaled to their respective grids where
appropriate). On each platform, we independently practice on ten
vendor expert kernels using Opus~4.7 and the same online budget as
on Trainium, with two evaluation repetitions
(\Cref{app:tenstorrent}). \artisan{} outperforms baselines by
$1.35$--$1.50\times$ on Wormhole and $1.47$--$1.51\times$ on
Blackhole on common verified kernels (13/13 and 12/13 coverage,
respectively, in both runs). Compared with the unassisted writer,
\artisan{} is $1.47\times$ and $1.50\times$ faster, respectively,
on their common verified kernels; the unassisted writer verifies
9/13 on both platforms in both runs.
Learned guides replace redundant per-node operand fetches with
block broadcasts; a diagnostic tool detects a compiler setting that
can silently corrupt results. Whereas Trainium optimization involves managing the accelerator's
on-chip memory hierarchy and coordinating its compute engines,
the corresponding Tenstorrent decisions also involve communication
across nodes. The learned knowledge is specific to the execution
model, while the learning mechanism remains unchanged.

\section{Related work}
\textbf{Agentic optimization.}
Search-based kernel optimizers, including Autocomp, KernelAgent,
Astra, and AlphaEvolve \citep{autocomp2025,cheng2026kernelagent,astra2025,alphaevolve2025},
improve individual kernels through executable feedback.
Other systems learn from code and optimization experience through
reinforcement learning, fine-tuning, or memory
\citep{kevin2025,nkiagent2026,accelopt2025}.
\artisan{} focuses on acquiring external hardware-specific
knowledge independently of a writer's optimization workflow.

\textbf{Learning reusable agent knowledge.}
Prior work learns prompts, insights, workflows, and tools
from feedback \citep{gepa2025,dspy2024,expel2024,voyager2023,autoguide2024,awm2025,latm2024,trove2024}.
\artisan{} uses expert--agent discrepancies to expose decisions
beyond the writer's observed trajectories, validates these decisions
on the device, and tests whether the acquired tools and guides enable
independent optimization.
In particular, tool-learning approaches such as LATM and TroVE
\citep{latm2024,trove2024} construct reusable tools to solve recurring
subproblems. In our setting, the diagnostic tool instead exposes
information about the writer's own implementation, yielding
candidate-specific observations that the writer can use to apply a guide. Prompt optimization methods such as GEPA and DSPy
learn instructions for a task distribution; practice couples
instructional knowledge with an executable means of recognizing its
applicability. This coupling is important when optimization decisions
depend on evolving code and measured execution rather than solely
on the task specification. The learned selector further couples
knowledge acquisition with task-conditional delivery, using feedback
from the writer. See \Cref{sec:related} for a broader discussion.

\section{Conclusion}
\artisan{} learns hardware-specific optimization knowledge through
practice: expert--agent discrepancies expose missing decisions,
device measurements establish their benefits, and independent use
validates reusable tools and guides. Across four accelerators, the knowledge changes with hardware while
the learning mechanism remains the same. The support improves unseen
kernels, transfers across frameworks, and complements stronger models.
Practice thus enables existing agents to acquire new optimization
knowledge as hardware evolves.

\clearpage

\section*{AI Disclosure Statement}
LLM agents are components of the method and the baselines studied in this paper. We also used generative AI tools to assist with implementing experiment and analysis scripts, preparing figures, and drafting and revising manuscript text. The authors reviewed all AI-assisted content and take full responsibility for the paper.

\section*{Impact Statement}
This paper presents work whose goal is to advance the field of Machine Learning. There are many potential societal consequences of our work, none which we feel must be specifically highlighted here.

\bibliography{verified_refs}
\bibliographystyle{icml2027}

\newpage
\appendix
\onecolumn
\crefalias{section}{appendix}\crefalias{subsection}{appendix}
\input{appendix.tex}

\end{document}

%% file: math_commands.tex
\usepackage{amsmath,amsfonts,bm}

\def\eqref#1{equation~\ref{#1}}

\def\1{\bm{1}}

\DeclareMathAlphabet{\mathsfit}{\encodingdefault}{\sfdefault}{m}{sl}
\SetMathAlphabet{\mathsfit}{bold}{\encodingdefault}{\sfdefault}{bx}{n}

%% file: appendix.tex
\section{Extended related work}
\label{sec:related}

\paragraph{Agentic kernel optimization.}
Autocomp uses device feedback to search over accelerator optimization choices \citep{autocomp2025}; KernelAgent and Astra organize GPU optimization into profiling, diagnosis, planning, and generation roles \citep{cheng2026kernelagent,astra2025}. LATS, FunSearch, and AlphaEvolve offer general mechanisms for tree or evolutionary search under executable rewards \citep{lats2024,funsearch2024,alphaevolve2025}. These approaches improve the optimization of individual tasks. \artisan{} learns hardware-specific knowledge from a separate practice set to complement such online procedures (\Cref{sec:transfer}).

\paragraph{Learning for kernel optimization.}
Kevin uses multi-turn reinforcement learning to improve CUDA generation \citep{kevin2025}; NKI-Agent fine-tunes on NKI code and refines its outputs through compilation and verification \citep{nkiagent2026}. AccelOpt learns optimization memories from slow--fast kernel pairs \citep{accelopt2025}. \artisan{} instead uses a writer's measured discrepancy from expert implementations to identify what knowledge to acquire, then tests whether that knowledge improves independent writer attempts. Its artifacts can augment a fixed writer without weight updates.

\paragraph{Reusable agent knowledge.}
Self-Refine and Reflexion use self-generated critiques or reflections \citep{selfrefine2023,reflexion2023}. ExpeL distills insights from experience, Voyager stores executable skills, Agent Workflow Memory learns recurring action sequences, and AutoGuide learns conditional guidelines \citep{expel2024,voyager2023,awm2025,autoguide2024}. Expert contrast in \artisan{} exposes optimization decisions beyond the writer's observed trajectories; device measurements establish their benefits, and independent use guides refinement.

\paragraph{Tool and prompt learning.}
ReAct, CRITIC, and Toolformer integrate tools with reasoning; SWE-agent designs interfaces for coding agents \citep{react2023,critic2024,toolformer2023,sweagent2024}. LATM and TroVE construct reusable tools \citep{latm2024,trove2024}, while DSPy/MIPROv2, TextGrad, and GEPA optimize instructions or prompts from feedback \citep{dspy2024,mipro2024,textgrad2024,gepa2025}. \artisan{} jointly learns diagnostic and implementation knowledge, connecting measurable hardware behavior to an applicable optimization procedure. Its practice loop evaluates both the acquired knowledge and its delivery through independent use.

\section{Benchmark and evaluation protocol}
\label{app:setup}

\subsection{Trainium~2 benchmark}
The 50 public NKI kernels come from the AWS NKI Library, documentation and tutorials, and the workload suites of Autocomp, AccelOpt, and NKI-Agent \citep{nkilib2026,nki2025,autocomp2025,accelopt2025,nkiagent2026}. The fixed split consists of ten practice kernels with public expert implementations and forty held-out kernels (\Crefrange{tab:eval-inventory}{tab:eval-inventory-cont}). We select official AWS implementations or tutorials when available, and otherwise the fastest verified implementation released by a prior NKI system.

The practice set covers \texttt{add\_rmsnorm\_matmul}, \texttt{attention\_core}, \texttt{cross\_entropy}, \texttt{csa\_2048}, \texttt{ffn\_block}, \texttt{gelu\_ffn}, \texttt{maxpool}, \texttt{mha}, \texttt{mha\_qkv\_proj}, and \texttt{proj\_norm\_proj}. The evaluation set shares recurring optimization patterns with practice, but has distinct kernel identities, compositions, and shape regimes. For example, attention practice targets 2,048-token sequences, while evaluation includes a 16,384-token online-attention update, grouped-query attention, and complete attention blocks. Different shapes change feasible tiles, SBUF/PSUM residency, DMA granularity, and engine overlap.

\Cref{tab:practice-expert} reports independent writers' performance on the practice tasks after learning, without access to the expert code. These writers match or improve all ten experts (geometric mean $1.15\times$, up to $1.36\times$). These tasks are excluded from the held-out evaluation. The remaining tables specify each evaluation workload and its dimensions (GEMM: general matrix multiplication; MHA: multi-head attention; SDPA: scaled dot-product attention; QKV: query/key/value).

\begin{table}[htbp]
\centering
\caption{\textbf{Independent writers on practice tasks after practice.} The writers receive the learned artifacts but not expert code; these ten tasks are excluded from held-out evaluation.}
\label{tab:practice-expert}
\footnotesize
\tabsetup
\renewcommand{\arraystretch}{1.16}
\setlength{\tabcolsep}{4pt}
\begin{tabular}{p{7.0cm}r>{\columncolor{tours}}r>{\columncolor{tours}}r}
\ttop
\theadrow \hd{Practice kernel (shape)} & \hd{Prior expert ($\mu$s)} & \cellcolor{toursh}\oh{\artisan{} ($\mu$s)} & \cellcolor{toursh}\oh{Speedup} \\
\tmid
$3\!\times\!3$ s1 maxpool, $4096^2$ & 583 & 428 & $1.36\times$ \\
Cross-entropy, $N{=}512$, $V{=}32000$ & 1,631 & 1,613 & $1.01\times$ \\
1-head causal SDPA, $S{=}2048$, $D{=}128$ & 149 & 134 & $1.11\times$ \\
Add+RMSNorm+matmul, $4096\!\times\!1024\!\times\!2048$ & 339 & 326 & $1.04\times$ \\
Causal MHA, $H{=}8$, $S{=}2048$, $D{=}128$ & 709 & 605 & $1.17\times$ \\
GELU-FFN, $D{=}4096$, $I{=}11264$ & 6,214 & 5,804 & $1.07\times$ \\
GEMM--RMSNorm--GEMM, $S{=}2048$, $D{=}4096$ & 5,217 & 4,840 & $1.08\times$ \\
MHA + fused QKV proj., $S{=}2048$, $D{=}4096$ & 1,580 & 1,428 & $1.11\times$ \\
32-head flash-attn core, $S{=}2048$, $D{=}128$ & 2,824 & 2,254 & $1.25\times$ \\
SwiGLU-FFN, $1024\!\times\!512\!\times\!2048$ & 9,834 & 7,581 & $1.30\times$ \\
\tmid
\hd{\textbf{Geometric mean} (10/10 beat-or-tie)} & & & \oh{\textbf{1.15$\times$}} \\
\tbottom
\end{tabular}
\end{table}

\begin{table}[htbp]
\centering
\caption{\textbf{The 40 unseen evaluation kernels (1--20).} Identifiers map readable workload names to benchmark tasks; dimensions and formulas summarize the task specifications. Continued in \Cref{tab:eval-inventory-cont}.}
\label{tab:eval-inventory}
\footnotesize
\tabsetup
\renewcommand{\arraystretch}{1.14}
\setlength{\tabcolsep}{3pt}
\rowcolors{2}{tzebra}{white}
\begin{tabular}{>{\color{tmuted}}r>{\raggedright\arraybackslash}p{2.3cm}>{\raggedright\arraybackslash}p{3.1cm}>{\raggedright\arraybackslash}p{6.65cm}}
\ttop
\theadrow \hd{\#} & \hd{Identifier} & \hd{Workload} & \hd{Principal shape or specification} \\
\tmid
1 & \nolinkurl{adamw} & AdamW optimizer step & $\theta,g,m,v:(10944,2048)$; weight decay $10^{-5}$, learning rate $10^{-2}$, $\beta=(0.9,0.999)$. \\
2 & \nolinkurl{attention_block} & LLaMA-2-7B attention, prefill & $x:(1,512,4096)$; $W_{q,k,v,o}:(4096,4096)$; RMSNorm, QKV projection, RoPE, causal attention, output projection, residual. \\
3 & \nolinkurl{bmm} & Batched matmul & $(16,4096,64)\mathbin{@}(16,64,4096)$. \\
4 & \nolinkurl{complex_epilogue} & GEMM with GELU epilogue & $\operatorname{GELU}(A^\top B+C)\odot D$; $A:(4096,4096)$, $B:(4096,8192)$. \\
5 & \nolinkurl{conv1d} & Depthwise 1D convolution & Input $(8,512,2048)$; weights $(512,1,3)$; 512 groups; padding 1. \\
6 & \nolinkurl{conv2d} & Dense 2D convolution & Input $(16,128,128,128)$; weights $(512,128,3,3)$; padding 1. \\
7 & \nolinkurl{csa_16384} & Flash-attention online update & One 128-query tile against 16,384 KV tokens; running output, normalizer, and maximum; fp32. \\
8 & \nolinkurl{cumsum} & Inclusive prefix sum & $x:(2048,2048)$; last-axis scan. \\
9 & \nolinkurl{falcon_mlp} & Falcon-7B GELU MLP & $x:(1,2048,4608)$; $W_{\rm up}:(18432,4608)$, $W_{\rm down}:(4608,18432)$. \\
10 & \nolinkurl{gated_proj} & SiLU-gated projection & $x:(1,2048,4096)$; gate and down-projection weights $(4096,4096)$. \\
11 & \nolinkurl{gelu} & Elementwise GELU & $x:(4096,11008)$; erf formulation. \\
12 & \nolinkurl{gelu_matmul} & GEMM and GELU & $\operatorname{GELU}(A^\top B)$; $A:(4096,8192)$, $B:(4096,1024)$. \\
13 & \nolinkurl{gqa} & Grouped-query attention & $Q:(1,32,2048,128)$; $K,V:(1,8,2048,128)$; query-to-KV head ratio $4:1$. \\
14 & \nolinkurl{groupnorm} & GroupNorm & $x:(16,64,256,256)$; 8 groups. \\
15 & \nolinkurl{layernorm} & GPT-2 Medium LayerNorm & $x:(1,1024,1024)$; normalized width 1024. \\
16 & \nolinkurl{llama7b_layer_decode} & LLaMA-2-7B decoder layer & $x:(1,1,4096)$; attention and SwiGLU MLP; intermediate width 11008; sequence length 1. \\
17 & \nolinkurl{logsumexp} & Stable log-sum-exp & $(128,4096)\rightarrow(128,1)$. \\
18 & \nolinkurl{lora_accelopt} & Rank-128 LoRA linear & $x:(4096,5120)$; $w:(5120,12288)$; adapters $(5120,128)$ and $(128,12288)$. \\
19 & \nolinkurl{lora_step} & Rank-16 LoRA adapter & $x:(1,2048,4096)$; $W:(4096,4096)$; adapters $(4096,16)$ and $(16,4096)$. \\
20 & \nolinkurl{mamba} & Mamba selective-scan SSM & $x:(1,256,2560)$; inner width 5120; state size 16. \\
\tbottom
\end{tabular}
\end{table}

\begin{table}[htbp]
\centering
\caption{\textbf{The 40 unseen evaluation kernels (21--40).} Continuation of \Cref{tab:eval-inventory}, with the same identifier and workload conventions.}
\label{tab:eval-inventory-cont}
\footnotesize
\tabsetup
\renewcommand{\arraystretch}{1.14}
\setlength{\tabcolsep}{3pt}
\rowcolors{2}{tzebra}{white}
\begin{tabular}{>{\color{tmuted}}r>{\raggedright\arraybackslash}p{2.3cm}>{\raggedright\arraybackslash}p{3.1cm}>{\raggedright\arraybackslash}p{6.65cm}}
\ttop
\theadrow \hd{\#} & \hd{Identifier} & \hd{Workload} & \hd{Principal shape or specification} \\
\tmid
21 & \nolinkurl{mamba_ssm} & Short selective scan & $x:(1,16,256)$; $A:(256,16)$; state size 16. \\
22 & \nolinkurl{matmul} & Dense GEMM & $(4096,5120)\mathbin{@}(5120,12288)$. \\
23 & \nolinkurl{matmul_add} & GEMM and bias add & $A^\top B+C$; $A:(4096,4096)$, $B:(4096,8192)$. \\
24 & \nolinkurl{matmul_add_relu} & GEMM, bias, and ReLU & $\operatorname{ReLU}(xW+b)$; $x:(1,2048,4096)$, $W:(4096,11264)$. \\
25 & \nolinkurl{matmul_add_rmsnorm} & GEMM, residual, RMSNorm & $\operatorname{RMSNorm}(xw+z)$; $x:(4096,2048)$, $w:(2048,2048)$. \\
26 & \nolinkurl{multi_matmul} & Chained matmul & $(AB)C$; operands $(4096,1024)$, $(1024,2048)$, and $(2048,4096)$. \\
27 & \nolinkurl{norm_qkproj} & RMSNorm and Q/K projection & $x:(1,2048,4096)$; $Q,K=\operatorname{RMSNorm}(x)W_{q,k}^{\top}$; output $Q+K$. \\
28 & \nolinkurl{qknorm} & Chameleon-7B QK-norm scores & $Q,K:(1,32,2048,128)$; per-head-dimension RMSNorm before attention scores. \\
29 & \nolinkurl{rmsnorm} & RMSNorm & $a:(512,4096)$; scale $g:(4096)$. \\
30 & \nolinkurl{rmsnorm_matmul} & RMSNorm and matmul & $\operatorname{RMSNorm}(x)w$; $x:(4096,1024)$, $w:(1024,2048)$. \\
31 & \nolinkurl{rmsnorm_proj} & LLaMA-2-7B normalized projection & $(\operatorname{RMSNorm}(x)\odot w)W_{\rm proj}^{\top}$; $x:(1,2048,4096)$. \\
32 & \nolinkurl{rope} & Rotary position embedding & $Q,K:(1,32,2048,128)$; sine and cosine tables $(2048,128)$. \\
33 & \nolinkurl{scaled_matmul} & Scaled-LHS GEMM & $(0.5A)^\top B$; $A:(4096,4096)$, $B:(4096,8192)$. \\
34 & \nolinkurl{sdattention} & Single-head causal SDPA & $q,k,v:(4096,64)$; scale $1/\sqrt{64}$; causal mask. \\
35 & \nolinkurl{silu} & Elementwise SiLU & $x:(4096,7168)$. \\
36 & \nolinkurl{softmax} & Softmax & $x:(4096,8192)$; last-axis reduction. \\
37 & \nolinkurl{swiglu} & SwiGLU FFN & $(\operatorname{SiLU}(xw_{\rm gate})\odot xw_{\rm up})w_{\rm down}$; $x:(4096,1024)$; intermediate width 3072. \\
38 & \nolinkurl{transformer_encoder_block} & Post-norm encoder block & $x:(8,512,512)$; 8 heads; FFN width 2048; bidirectional attention. \\
39 & \nolinkurl{transpose} & 3D tensor transpose & $x:(512,512,512)$; swap axes 1 and 2. \\
40 & \nolinkurl{transpose_matmul} & Transposed-LHS GEMM & $\mathrm{lhs}^{\top}\mathrm{rhs}$; lhs $(2048,4096)$, rhs $(2048,10944)$. \\
\tbottom
\end{tabular}
\end{table}

\subsection{Measurement and reporting}
\label{app:metrics}

\paragraph{Verification and timing.}
After optimization, the selected kernel is checked on five full-shape input sets (seeds 1001--1005) against an FP32 PyTorch reference. Floating-point inputs follow a standard normal distribution and are cast to the specified dtype (primarily BF16, with some FP32). Verification requires \texttt{torch.allclose} with \texttt{rtol=2e-2} and \texttt{atol=1e-2} on all five inputs. All 40 final \artisan{} kernels pass (200/200 kernel--input checks). Serial remeasurement uses five warm-up and 20 timed iterations; latency is their median (P50). The \nkipy{} source is withheld from writers and excluded from candidate selection.

\paragraph{Aggregation.}
Each agentic condition is run three times. We select the run with the median verified-set geometric-mean speedup, and report its coverage and token use. For method $M$, let $V_M$ denote its verified set, $n_M=|V_M|$, and $t_{\rm ref}(c)$ and $t_M(c)$ denote reference and candidate latencies. Then
\begin{equation*}
G_M(V_M)=\exp\!\left[\frac{1}{n_M}\sum_{c\in V_M}\log\frac{t_{\rm ref}(c)}{t_M(c)}\right].
\end{equation*}
The all-task score in \Cref{eq:objective} is $G_M(V_M)^{n_M/40}$, assigning $1\times$ to unverified tasks. For standalone \artisan{}, all 40 tasks verify, and the common verified set with $M$ is $V_M$. \Cref{tab:r2-rescoring} reports all-task scores rescored from the displayed rounded verified-set means and paired comparisons on $V_M$. The paired 95\% bootstrap intervals resample kernels within $V_M$, conditional on the selected repetitions; they do not capture between-run variation. Standalone \artisan{} spans $1.56$--$1.58\times$ across its three repetitions.

\begin{center}
{\small\setlength{\tabcolsep}{4pt}
\captionof{table}{All-task scores and common-set paired comparisons for \Cref{tab:main,tab:ablations}. A on $V$ is standalone \artisan{} on the row's verified subset. Intervals here use paired kernel resampling.}
\label{tab:r2-rescoring}
\begin{tabular}[t]{@{}lrrl@{}}
\toprule
Method & Eq.~(1) & A on $V$ & Ratio [95\% CI] \\
\midrule
GEPA & 1.36 & 1.55 & 1.13 [1.05, 1.24] \\
DSPy/MIPROv2 & 1.34 & 1.59 & 1.18 [1.08, 1.31] \\
ExpeL & 1.31 & 1.55 & 1.17 [1.09, 1.33] \\
Voyager & 1.30 & 1.59 & 1.21 [1.07, 1.27] \\
AutoGuide & 1.27 & 1.58 & 1.23 [1.07, 1.49] \\
Autocomp & 0.99 & 1.61 & 1.63 [1.26, 2.09] \\
AccelOpt & 0.56 & 1.59 & 2.89 [2.04, 4.15] \\
NKI-Agent & 0.46 & 1.58 & 3.43 [2.37, 5.00] \\
AlphaEvolve-style & 1.15 & 1.46 & 1.15 [1.07, 1.25] \\
\bottomrule
\end{tabular}
\hspace{2.5em}
\begin{tabular}[t]{@{}lrrl@{}}
\toprule
Variant & Eq.~(1) & A on $V$ & Ratio [95\% CI] \\
\midrule
Guides only & 1.51 & 1.58 & 1.05 [1.00, 1.10] \\
Tools only & 1.45 & 1.58 & 1.09 [1.03, 1.15] \\
Experts + docs & 1.18 & 1.59 & 1.34 [1.17, 1.55] \\
Full library & 1.33 & 1.63 & 1.19 [1.11, 1.29] \\
Random guides & 1.29 & 1.57 & 1.19 [1.08, 1.31] \\
Three attempts & 1.24 & 1.65 & 1.29 [1.09, 1.65] \\
One attempt & 1.16 & 1.49 & 1.22 [1.11, 1.36] \\
Sonnet 4.6 & 1.29 & 1.59 & 1.22 [1.10, 1.38] \\
\bottomrule
\end{tabular}
}
\end{center}

Under the all-task objective, the writer without artifacts scores approximately $0.93\times$; LATS, KernelAgent, and Astra score $1.15\times$, $0.96\times$, and $0.93\times$, respectively. At full coverage, the all-task and verified-set scores coincide (including \artisan{} and the four pipelines augmented with its support).

\paragraph{Token accounting and split audit.}
For the selected repetition, we sum input and output tokens across all online calls (including unsuccessful attempts), then average over the forty tasks. This excludes practice expenditure, reported separately in \Cref{app:amortized-budget}. Before evaluation, a scanner checks delivered content against 94 patterns targeting held-out identifiers, operator names, shape constants, and expert-code fragments. It detects no matches in the evaluated content and 233 planted matches in a positive control. Practice accesses only its designated ten tasks.

\subsection{Baseline instantiations}
\label{app:baseline-artifacts}

The five practice baselines learn from the same ten experts and freeze their outputs for evaluation. DSPy/MIPROv2 produces a 1,622-character instruction and three demonstrations; GEPA produces an evolved prompt with 11 hardware rules; ExpeL stores 20 textual insights; Voyager stores named, parameterized code skills; and AutoGuide stores advice indexed by operation, reduction, and dtype conditions. These products describe the learned support in our NKI instantiations.

All conditions use Claude Opus~4.7, provider-default reasoning settings, the same harness, and the common six-attempt, three-turn outer budget; prompt-, memory-, and evolutionary-search adaptations additionally use a 30-call cap per kernel. Each method retains its native procedure and support. AlphaEvolve-style search maintains a separate population for each task. The paired pipeline variants add \artisan{}'s frozen library and selector without changing their native search procedures.

For the KernelAgent and Astra ports, we replace CUDA/Triton interfaces, profiler fields, and optimization guidance with their NKI counterparts, preserving agent roles, handoffs, control logic, and stopping rules \citep{cheng2026kernelagent,astra2025}. LATS preserves tree search, reflection, selection, and backpropagation, with correctness-gated latency as reward \citep{lats2024}. All entries in \Cref{tab:main} are measured in our harness. The experts-plus-documentation ablation delivers the ten practice implementations and official optimization documentation directly, keeping the writer, harness, and online budget fixed.

\section{Practice and learned artifacts}
\label{app:method}
\label{app:artifact-example}

\subsection{Agent roles and information flow}
\label{app:practice-agents}
\Cref{alg:practice} uses three separately prompted roles. Their contexts separate the writer's independent optimization from expert-guided analysis; the following condensed prompt excerpts illustrate their interfaces.

\paragraph{\textsc{Sample}.}
Three fresh writers independently receive a correct starting kernel, the task, documentation, harness, and selected artifacts $\mathcal{A}_t$. They do not receive the expert, contrast ladder, or other agents' conversations. The correct starting kernel isolates optimization during practice; held-out evaluation starts from the task specification.
\begin{quote}\small
Optimize the given correct kernel while preserving its semantics. Use the delivered diagnosis cards and guides when their stated conditions hold, run the diagnostic tools on each revised candidate, and use compilation, correctness, latency, and profiling feedback to decide the next change. Return the fastest verified kernel you find.
\end{quote}

\paragraph{\textsc{Contrast}.}
The analyst receives sampled candidates, the expert, and harness access. From the fastest verified sample it builds a ladder of measured optimization decisions.
\begin{quote}\small
Determine why the expert is faster, where the difference occurs, and how it is realized. Test one structural mechanism at a time by applying it to the current kernel and measuring the result. Support every retained mechanism with a code location and device measurement; discard explanations that do not survive this intervention.
\end{quote}

\paragraph{\textsc{Extract}.}
The builder receives the accepted before/after transition, its evidence, the current library, and unsuccessful writer trajectories when available.
\begin{quote}\small
From this isolated before/after change, build support for a future writer operating on its own kernel. State the observable finding and evidence, localize where it occurs, explain why it matters, give an executable target-hardware procedure, and specify a post-check. Generalize beyond this task: omit operator names, shape constants, latency values, and expert-specific code.
\end{quote}

\subsection{Validation and revision budgets}
\label{app:practice-validation}
Each ladder transition must preserve full-shape correctness and reduce latency (\Cref{eq:rung}); jointly beneficial transformations are tested together. The extracted diagnosis and guide must identify behavior present before the change, absent in the expert, and resolved afterward. An audit checks that artifacts omit practice-specific operator names, shape constants, and expert-code fragments.

The independent-use test (\Cref{eq:sufficient}) accepts a task library when at least two of three fresh writers produce verified kernels within $1.03\times$ of expert latency. Each task allows up to 24 revision rounds within 600 seconds. A task library that fails the test within these limits is discarded.

Unsuccessful trajectories guide targeted revisions: a failed diagnosis motivates a diagnostic tool; an unsuccessful implementation motivates concrete primitive contracts or worked examples; an inapplicable or omitted artifact motivates a selector update. If a writer's best kernel still falls short, \textsc{Contrast} starts another ladder from that kernel. This loop evaluates whether the writer can use the acquired support, in addition to testing the performance of the underlying optimization.

\subsection{Representative artifacts}
\label{app:selected-tools}
\label{app:selected-guides}
The Trainium~2 library contains 51 diagnostic tools and 37 optimization guides. \Cref{tab:diagnostic-tools} pairs eight representative diagnoses with corresponding optimization procedures. Tools report measurements on the current candidate; guides specify conditional changes and post-checks. The full library is stored in \nolinkurl{artifacts/artifacts.json} in the accompanying implementation.

\begin{table}[htbp]
\centering
\caption{\textbf{Representative diagnostic tools and optimization guides.} Each tool exposes a behavior in the candidate; the guide describes an applicable revision.}
\label{tab:diagnostic-tools}
\label{tab:worked-change-guides}
\footnotesize
\tabsetup
\renewcommand{\arraystretch}{1.12}
\setlength{\tabcolsep}{4pt}
\begin{tabular}{>{\raggedright\arraybackslash}p{0.19\linewidth}>{\raggedright\arraybackslash}p{0.34\linewidth}>{\raggedright\arraybackslash}p{0.37\linewidth}}
\ttop
\theadrow \hd{Optimization} & \hd{Diagnostic observation} & \hd{Conditional procedure} \\
\tmid
Elementwise fusion & Attribute consecutive elementwise operations to scalar/vector time relative to matrix activity. & Fuse compatible operations with supported NKI primitives; verify correctness and reduced exposed elementwise work. \\
Free-dimension tiling & Compare tile width to efficient execution granularity and identify excessive instruction counts. & Widen the free dimension within legality and resource limits; check instruction count and latency. \\
Operand reuse & Count repeated main-memory fetches per input tensor across loop iterations. & Reorder or block computation to load once and reuse on-chip data; check reload counts. \\
Transpose elimination & Attribute transpose time to tensor operations and identify costly layout conversions. & Change layouts or operand roles to reduce transpose work; remeasure transpose time. \\
DMA coalescing & Identify regions issuing many small transfers using the DMA-size histogram. & Restructure accesses along legal partition/free dimensions for fewer, larger transfers. \\
Intermediate residency & Identify producer--consumer pairs whose intermediates are spilled to and reloaded from main memory. & Fuse or tile producer and consumer within on-chip capacity; check intermediate traffic. \\
DMA overlap & Compare DMA and compute timelines to find exposed transfers with independent compute. & Prefetch or double-buffer transfers; check the exposed DMA intervals. \\
Engine overlap & Compare engine activity to identify idle intervals with independent work on another engine. & Retile or reorder operations to overlap engines; verify the revised timeline. \\
\tbottom
\end{tabular}
\end{table}

\section{Learning and deploying the selector}
\label{app:retrieval}

The selector is refined during practice using task facts, artifact scopes, and independent-use feedback. The practice agent may revise parsers, metadata, applicability checks, ranking, or rendering. As task libraries are pooled, regression tests on previously accepted tasks use the expanded library: missing useful support triggers broader or corrected conditions, while distracting support motivates more selective rules.

\Cref{alg:retrieval} specifies the frozen Trainium~2 selector. Given the task text $s_t$ and metadata $m_t$, it extracts operation, shape, and dtype facts $\psi(t)$, filters by learned scope predicates $\sigma_a$, ranks by family-tag overlap $r_f(a,t)$, and respects a top-$k$ and rendered-length cap $C_{\max}$. Ties encourage diversity across practice sources $s(a)$. The resulting artifacts are supplied before optimization; candidate-specific diagnostic conditions are evaluated by the writer during optimization. Library contents, parser, ranking, predicates, and caps remain fixed on held-out tasks.

\begin{algorithm}[htbp]
\caption{Frozen selector at deployment}
\label{alg:retrieval}
\footnotesize
\begin{NoHyper}
\begin{algorithmic}[1]
\REQUIRE Task $t=(s_t,m_t)$; frozen library $\mathcal L$; scope predicates $\sigma_a$; top-$k$ and cap $C_{\max}$
\ENSURE Delivered tools and guides $\mathcal A_t=\rho(t;\mathcal L)$
\STATE $\psi(t)\gets\operatorname{ParseFacts}(s_t,m_t)$
\STATE $\mathcal E_t\gets\{a\in\mathcal L:\sigma_a(\psi(t))=\mathrm{TRUE}\}$
\STATE $\mathcal A_t\gets\emptyset$
\WHILE{$|\mathcal A_t|<k$ and $\mathcal E_t\neq\emptyset$}
    \STATE choose $a\in\mathcal E_t$ maximizing $r_f(a,t)$
    \STATE \hspace{0.6em}break ties by the fewest selected artifacts with source $s(a)$, then stable identifier
    \STATE $\mathcal A_t\gets\mathcal A_t\cup\{a\}$; $\mathcal E_t\gets\mathcal E_t\setminus\{a\}$
\ENDWHILE
\WHILE{$|\operatorname{Render}(\mathcal A_t)|>C_{\max}$}
    \STATE remove the lowest-ranked artifact from $\mathcal A_t$
\ENDWHILE
\STATE \textbf{return} $\mathcal A_t$
\end{algorithmic}
\end{NoHyper}
\end{algorithm}

\section{Controlled studies of hardware adaptation}
\label{app:motiv}

\subsection{Optimization with documentation and execution feedback}
We study six kernels (\texttt{maxpool}, \texttt{cross\_entropy}, \texttt{csa\_2048}, \texttt{ffn\_block}, \texttt{proj\_norm\_proj}, and \texttt{add\_rmsnorm\_matmul}) with Opus~4.7, three independent runs per task and three optimization rounds per run (18 runs). The writer receives 15.9k characters of official NKI tutorials and primitive listings, plus compiler/runtime diagnostics, full-shape correctness, latency, and profiler summaries after each round.

From scratch, 5/18 runs produce a verified kernel; cross-entropy, single-head causal attention, and chained projection--normalization fail in all three repetitions. To distinguish initial implementation from optimization, we repeat the study from correct starting kernels. Latency improves in 10/18 runs, and by more than 5\% in 7/18. Correct outputs are compared with verified public expert implementations or released prior-system outputs. The results motivate support that connects available documentation and device feedback to concrete optimization decisions.

\subsection{Separating diagnosis and realization}
\label{app:gap-controls}

The two controls isolate locating a repair and realizing a target design. For each kernel and condition, we run Opus~4.7 ten times while holding the starting kernel, device feedback, and candidate budget fixed. Counts pool candidate outcomes across runs: six candidates per run for diagnosis, and 24 for realization.

\paragraph{Diagnosis.}
Both conditions receive the same final-block repair rule and execution feedback. A diagnostic report in the second condition localizes the affected region. Success requires verification on both the target shape and held-out shapes with different final-block occupancy.

{\centering\small
\begin{tabular}{@{}lrr@{}}
\toprule
Kernel & Rule + feedback & Rule + feedback + report \\
\midrule
\texttt{mha\_qkv\_proj} & 5/60 & 59/60 \\
\texttt{rmsnorm\_proj} & 1/60 & 60/60 \\
\textbf{Total} & \textbf{6/120} & \textbf{119/120} \\
\bottomrule
\end{tabular}\par}

\paragraph{Realization.}
Both conditions receive the same intended design, expressed either as the agent's own written lesson or as a practiced guide with NKI implementation details. For \texttt{norm\_qkproj}, the design requires coordinated operand layout, tiling, and on-chip placement; for \texttt{cumsum}, it maps the prefix sum to the native scan. Success denotes realization of the designated design.

{\centering\small
\begin{tabular}{@{}lrrr@{}}
\toprule
Kernel & Written design & Worked guide & Latency (written design $\to$ worked) \\
\midrule
\texttt{norm\_qkproj} & 11/240 & 240/240 & 2,112 $\to$ 1,390\,$\mu$s \\
\texttt{cumsum} & 0/240 & 240/240 & 223 $\to$ 148\,$\mu$s \\
\bottomrule
\end{tabular}\par}

Across the two kernels, guide-based realization rises from 11/480 to 480/480 candidates. A third condition naming only the design yields 10/240 on \texttt{norm\_qkproj}. These controls separate knowing the intended change from locating and implementing it; \Cref{tab:ablations} evaluates the complementary end-to-end contribution of tools and guides.

\subsection{Case study: from compiler feedback to hardware mapping}
\label{app:mismatched-model}
\Cref{tab:ce-trace} follows a cross-entropy run across three rounds. The revisions address compiler errors locally but leave incompatible data representations or dependencies in the code. In all three projection--normalization repetitions, a whole-tensor load (\texttt{weight\_sb[0,:]=nl.load(weight[:])}) likewise violates the relevant 128-partition limit \citep{nki2025}. These observations identify concrete adaptation targets in representation, layout, and memory organization: compiler errors expose invalid candidates, while an optimization guide can explain a compatible implementation procedure.

\begin{table}[htbp]
\centering
\caption{\textbf{Three unsuccessful rounds on a cross-entropy kernel.}
Each row shows a generated candidate and the feedback observed in the same optimization run.}
\label{tab:ce-trace}
\footnotesize
\tabsetup
\renewcommand{\arraystretch}{1.2}
\setlength{\tabcolsep}{4pt}
\rowcolors{2}{tzebra}{white}
\begin{tabular}{>{\color{tnavy}\bfseries}c>{\raggedright\arraybackslash}p{5.2cm}>{\raggedright\arraybackslash}p{6.9cm}}
\ttop
\theadrow \hd{\mdseries Round} & \hd{Candidate operation} & \hd{Observed feedback and unresolved issue} \\
\tmid
0 &
\texttt{nl.add(row\_sum, s)}
&
\leavevmode{\color{terr}\texttt{Unexpected output dependencies}}; scalar accumulation is incompatible with the required dependency structure. \\

1 &
\texttt{nl.load(targets[...])}
&
\leavevmode{\color{terr}\texttt{Unsupported dtype 'int64'}}; the candidate attempts to load an unsupported index representation. \\

2 &
\texttt{targets.view(nl.int32)}\newline
\texttt{.reshape((N,2))}
&
The {\color{terr}\texttt{int64}} failure persists despite a reinterpretation-and-reshape workaround, because the revision does not resolve the underlying representation requirement. \\
\tbottom
\end{tabular}
\end{table}

\subsection{Implementation audit on held-out kernels}
\label{app:implementation-audit}
To connect aggregate speedups to optimization behavior, \Cref{tab:implementation-audit} compares ten held-out kernels with verified alternatives that omit the indicated technique. Across the forty tasks, \artisan{} uses specialized instructions in 18 kernels (seven for AccelOpt and zero for the unassisted writer) and explicit engine scheduling in ten. Across the ten audited cases, it is faster than 72 of 75 verified alternatives omitting the listed technique.

\begin{table}[htbp]
\centering
\caption{Implementation audit on ten held-out Trainium~2 kernels. Adoption counts cover the 11 other methods. The median uses verified outputs that omit the listed implementation. Latencies are full-kernel measurements repeated on the same device.}
\label{tab:implementation-audit}
\footnotesize\setlength{\tabcolsep}{3pt}
{
\begin{tabular}{@{}lp{0.34\linewidth}rrrr@{}}
\toprule
Kernel & Implementation & Used & \artisan{} & Median & Ratio \\
 & & (of 11) & ($\mu$s) & ($\mu$s) & \\
\midrule
\texttt{mamba} & Native scan for recurrence & 1 & 1,413 & 6,015 & 4.3$\times$ \\
\texttt{sdattention} & Cross-block accumulation in PSUM & 5 & 329 & 915 & 2.8$\times$ \\
\texttt{attention\_block} & Full-row tile in one instruction & 4 & 2,055 & 3,788 & 1.8$\times$ \\
\texttt{csa\_16384} & Skip fully masked tiles & 0 & 136 & 174 & 1.3$\times$ \\
\texttt{mamba\_ssm} & Prefetch during computation & 3 & 90 & 116 & 1.3$\times$ \\
\texttt{layernorm} & Native \texttt{bn\_stats} & 1 & 94 & 116 & 1.2$\times$ \\
\texttt{falcon\_mlp} & DMA transpose and copy & 5 & 9,401 & 11,681 & 1.2$\times$ \\
\texttt{gated\_proj} & BF16 operands, FP32 accumulation & 2 & 1,907 & 2,187 & 1.15$\times$ \\
\texttt{llama7b\_layer\_decode} & Reused operand stays stationary & 4 & 1,084 & 1,202 & 1.1$\times$ \\
\texttt{norm\_qkproj} & Fused activation, scale, reduction & 2 & 1,263 & 1,394 & 1.1$\times$ \\
\bottomrule
\end{tabular}}
\end{table}

\section{Online exploration and amortized cost}
\label{app:online-budgets}
To evaluate whether additional online exploration yields similar gains, we increase the budgets of Autocomp, AccelOpt, and AlphaEvolve-style search. \Cref{tab:online-budgets} uses verified-set geometric means and online LLM calls per held-out kernel. The five practice baselines instead freeze their learned support for deployment under the common NKI writer budget.

\par\noindent\begin{minipage}{\linewidth}\centering\small
\captionof{table}{Higher-budget online search on Trainium~2. Speedups are verified-set geometric means over \nkipy{}. Calls are per held-out kernel and cover online generation and search. The amortized column gives speedup and calls after transferring the one-time \artisan{} practice cost to online search.}
\label{tab:online-budgets}
{
\begin{tabular}{@{}lrrrr@{}}
\toprule
Method & Common budget & Amortized (calls) & Higher budget & Online calls \\
\midrule
Autocomp & $0.99\times$ & $1.04\times$ (33) & $1.21\times$ & 244 \\
AccelOpt & $0.55\times$ & $1.11\times$ (31) & $1.18\times$ & 138 \\
AlphaEvolve-style & $1.27\times$ & $1.14\times$ (33) & $1.25\times$ & 150 \\
\bottomrule
\end{tabular}}\end{minipage}\par

\artisan{} reaches $1.58\times$ with 24 online calls per kernel. The strongest extended-search result is $1.25\times$ at 150 calls. The transpose-heavy case in \Cref{tab:transpose-profile} illustrates a difference in exploration behavior: both search pipelines retain vector-heavy data rearrangement, while the practiced writer uses a mapping with less vector work. On Trainium~2, layout conversion can consume compute-engine time or be combined with data movement \citep{trn2-dma-transpose}. The three implementations perform similar tensor-engine work, but the search pipelines issue roughly ten times as many vector instructions.

\subsection{Amortizing practice cost}
\label{app:amortized-budget}
Practice on ten kernels uses 1.32M input and 0.25M output tokens for \artisan{} (\$14), versus 0.89M input and 0.75M output for GEPA (\$22). Over forty deployment tasks, \artisan{}'s practice contributes 33k input and 6,250 output tokens per task (\$0.35; GEPA: \$0.55). The corresponding deployment expenditure of \artisan{} is 320k input and 52k output tokens per task.

We compare methods after amortizing one-time practice expenditure across forty tasks and translate budget allowances into extra online calls using each baseline's typical token consumption. This approximately matches cost through call allotments, since realized token lengths vary by trajectory. Search-only baselines receive 31--33 calls per task (\Cref{tab:online-budgets}), and the five learning baselines receive approximately two to five additional calls. The strongest amortized learning baseline reaches $1.38\times$ over \nkipy{}, compared with $1.58\times$ for \artisan{}.

\par\noindent\begin{minipage}{\linewidth}\centering\small
\captionof{table}{Verified-set speedup over \nkipy{} for the practice baselines after amortizing practice over the 40 held-out tasks.}
\label{tab:amortized-practice}
{
\begin{tabular}{@{}lrr@{}}
\toprule
Method & Common budget & Amortized budget \\
\midrule
GEPA & $1.37\times$ & $1.37\times$ \\
DSPy/MIPROv2 & $1.35\times$ & $1.38\times$ \\
ExpeL & $1.32\times$ & $1.35\times$ \\
Voyager & $1.31\times$ & $1.30\times$ \\
AutoGuide & $1.28\times$ & $1.30\times$ \\
\bottomrule
\end{tabular}}\end{minipage}\par

\section{Additional accelerator platforms}
\label{app:tenstorrent}

\paragraph{Trainium~3.}
On AWS-provisioned Trainium~3 systems, we evaluate the same held-out workload benchmark as on Trainium~2 and independently repeat practice with Opus~5.5 using six shared AWS expert kernels for all practice methods. This platform introduces packed MX operands with separate scale tiles, quantized layouts, and overlapped background transpose operations \citep{aws2025trainium3}. The results in \Cref{tab:newer-platform} measure adaptation to this generation rather than reuse of the Trainium~2 artifacts.

\paragraph{Tenstorrent setup.}
Wormhole n150 and Blackhole p150 have $8\times8$ and $11\times10$ grids of RISC-V-based compute nodes. TT-Lang kernels coordinate read, compute, and write programs through on-chip buffers; nodes can multicast blocks over the on-chip network. We independently practice on the same ten workloads on each platform using vendor-written TT-Lang expert kernels, and evaluate both platforms on the same thirteen held-out workloads (\Cref{tab:tt-tasks}). The latency reference is the vendor's stock TT-NN implementation. All tensors use BF16; Blackhole scales shapes to its grid (e.g., $2560\times7040$ for matmul-based evaluation tasks).

We use Opus~4.7, the six-attempt, three-turn budget, and the fastest-verified-candidate selection rule. Verification uses three input seeds against an FP32 PyTorch reference; latency is the minimum of five timed calls after three warm-ups. Kernels must be self-contained TT-Lang modules without TT-NN compute calls or external code loads. Each method is run twice, and pairwise performance is measured on the common verified kernels for each of the four run pairings (\Cref{tab:tt-results}).

\par\noindent\begin{minipage}{\linewidth}\centering\small
\captionof{table}{Tenstorrent tasks. Shapes are (rows, columns) of the output on Wormhole.}
\label{tab:tt-tasks}
\begin{tabular}{@{}llr@{}}
\toprule
Split & Task & Output shape \\
\midrule
Practice & Dense matmul $a\,b$ (two sizes) & $4096{\times}3584$, $8192{\times}7168$ \\
Practice & Matmul, bias, ReLU: $\mathrm{relu}(a\,b+c)$ (two sizes) & $4096{\times}3584$, $8192{\times}7168$ \\
Practice & Elementwise $a\,b+c$ and $(a\,b+c)\,d$ & $4096{\times}4096$ \\
Practice & Broadcast $a_{i}\,b_{j}+c$ & $8192{\times}4096$ \\
Practice & SiLU & $8192{\times}4096$ \\
Practice & LayerNorm; softmax (last dimension) & $8192{\times}4096$ \\
\midrule
Evaluation & Matmul with GELU epilogue & $4096{\times}3584$ \\
Evaluation & Linear layer with row bias and ReLU & $4096{\times}3584$ \\
Evaluation & Scaled matmul $(a\,b)\,s$ & $4096{\times}3584$ \\
Evaluation & Chained matmul $(a\,b)\,c$ & $2048{\times}3584$ \\
Evaluation & LoRA linear $x\,w+(x\,a)\,b$, rank 32 & $4096{\times}3584$ \\
Evaluation & SiLU-gated projection & $2048{\times}3584$ \\
Evaluation & SwiGLU feed-forward & $2048{\times}1792$ \\
Evaluation & Attention scores $q\,k^{\top}/\sqrt{d}$ & $4096{\times}3584$ \\
Evaluation & RMSNorm & $8192{\times}4096$ \\
Evaluation & RMSNorm followed by projection & $4096{\times}3584$ \\
Evaluation & LogSumExp (last dimension) & $8192{\times}1$ \\
Evaluation & GELU & $8192{\times}4096$ \\
Evaluation & Elementwise $\exp(-(a-b)^2)\,c$ & $4096{\times}4096$ \\
\bottomrule
\end{tabular}\end{minipage}\par

\par\noindent\begin{minipage}{\linewidth}\centering\small
\captionof{table}{Tenstorrent results over two independent runs per method. \emph{Faster by}: geometric mean, over the kernels both methods verify, of how much faster \artisan{}'s kernel is; mean over the four run pairings.}
\label{tab:tt-results}
\begin{tabular}{@{}lcccc@{}}
\toprule
 & \multicolumn{2}{c}{Wormhole n150} & \multicolumn{2}{c}{Blackhole p150} \\
\cmidrule(lr){2-3}\cmidrule(lr){4-5}
Method & Verified (run 1, run 2) & \artisan{} faster by & Verified (run 1, run 2) & \artisan{} faster by \\
\midrule
\artisan{} & 13/13, 13/13 & --- & 12/13, 12/13 & --- \\
ExpeL & 11/13, 12/13 & $1.35\times$ & 12/13, 12/13 & $1.50\times$ \\
Voyager & 12/13, 12/13 & $1.42\times$ & 10/13, 12/13 & $1.47\times$ \\
DSPy/MIPROv2 & 9/13, 9/13 & $1.43\times$ & 9/13, 10/13 & $1.51\times$ \\
GEPA & 9/13, 8/13 & $1.50\times$ & 12/13, 10/13 & $1.48\times$ \\
Writer without artifacts & 9/13, 9/13 & $1.47\times$ & 9/13, 9/13 & $1.50\times$ \\
\bottomrule
\end{tabular}\end{minipage}\par

\paragraph{Learned optimization behavior.}
Without the practiced support, writers repeatedly read shared operand blocks from memory across nodes. A learned guide instead reads each block once at the edge of the grid and multicasts it along a row or column, bringing matmul-based kernels to the level of the vendor's hand-written reference. A diagnostic tool also tests alternate operation settings to locate a correctness issue: an accumulation setting recommended for matmul can corrupt operations that broadcast an operand. The learned support addresses the distributed execution model, as distinct from the engine and memory decisions learned on Trainium.